\documentclass[11pt]{article}

\usepackage{iclr2025_conference,times}
\usepackage{amsmath,amssymb,amsthm}
\usepackage{bm}
\usepackage{mathtools}
\usepackage{booktabs}
\usepackage{graphicx}
\usepackage{microtype}
\usepackage{hyperref}
\usepackage{url}
\usepackage{xcolor}
\hypersetup{colorlinks=true,linkcolor=blue!50!black,citecolor=blue!50!black,urlcolor=blue!50!black}
\usepackage{wrapfig}
\usepackage{subcaption}
\usepackage{multirow}
\usepackage{multicol}

\newcommand{\R}{\mathbb{R}}
\newcommand{\E}{\mathbb{E}}
\newcommand{\N}{\mathcal{N}}
\newcommand{\cP}{\mathcal{P}}
\newcommand{\KL}{\mathrm{KL}}
\newcommand{\PMI}{\mathrm{PMI}}

\newcommand{\given}{\,\vert\,}
\newcommand{\grad}{\nabla}

\newcommand{\eps}{\varepsilon}
\newcommand{\bx}{\mathbf{x}}
\newcommand{\by}{\mathbf{y}}

\newcommand{\bu}{\mathbf{u}}
\newcommand{\bC}{\mathbf{C}}
\newcommand{\bs}{\mathbf{s}}

\newcommand{\bW}{\mathbf{W}}
\newcommand{\bzero}{\mathbf{0}}
\newcommand{\bI}{\mathbf{I}}

\newcommand{\pdata}{p}
\newcommand{\prodref}{\mu\otimes\nu}
\newcommand{\inner}[2]{\langle #1,\,#2\rangle}
\newcommand{\Pim}{\Pi(\mu,\nu)}
\newcommand{\reproj}{\operatorname{reproj}}

\newcommand{\uhat}{\widehat{\bu}}
\newcommand{\yhat}{\widehat{\by}}

\newcommand{\cB}{\mathcal{B}}
\DeclareMathOperator*{\argmin}{arg\,min}

\newtheorem{proposition}{Proposition}

\newtheorem{corollary}{Corollary}

\newtheorem{definition}{Definition}

\title{On Data-Regularized Entropic Optimal Transport and Exponentially-Tilted Joint Diffusion Models}

\author{Marco Bertolini\ ,  Tuan Le \ \& Djork-Arn\'e Clevert\\
Machine Learning Research\\ 
Pfizer Worldwide Research Development and Medical \\
Friedrichstraße 110, 10117 Berlin, Germany\\
\texttt{\{marco.bertolini,tuan.le,djork-arne.clevert\}@pfizer.com}
}

\iclrfinalcopy

\begin{document}
\maketitle

\begin{abstract}

We show that any exponentially-tilted diffusion model trained on a joint distribution solves an
entropy-regularized optimal transport (OT) problem with the data coupling as
reference, which we denote ``data-regularized'' entropic OT problem. We show that our
proposed solution is optimal with respect to shifted marginals and we derive its exact relation
to the classical entropic OT plan through a
mutual information identity. 
Thanks to the flexibility in choosing data couplings and cost functions, our framework readily applies across diverse domains in chemistry and biology that typically require computationally intensive OT or Schrödinger Bridge algorithms. Crucially, by training a single joint diffusion model with standard score matching, our approach avoids complex iterative training schemes while achieving near state-of-the-art performance on several challenging tasks: molecular detoxification (mapping toxic molecules to inactive counterparts), single-cell perturbation response prediction, and transition path sampling in molecular dynamics.

\end{abstract}

\section{Introduction}
\label{sec:intro}

A broad class of modern generative modeling methods can be framed in terms of dynamical transport of probability mass between two distributions. These approaches differ primarily in the choice of the prior distribution and the type of stochastic process that governs the evolution of the mass \citep{gardiner1985handbook, sarkka2019applied}.
In diffusion models \citep{ho2020denoising, hyvarinen2005estimation, yang2023diffusion, luo2022understanding}, the prior is typically a tractable noise distribution, the dynamics is described by a pair of stochastic differential equations (SDEs) \citep{song2020score, tang2024score}, and the model is trained via score matching to learn a denoising network \citep{pascal_vincent_denoising_2011, song_2019, song2020sliced, song2021maximum}.
Flow matching \citep{lipman2022flow, liu2023flow}, on the other hand, seeks to learn a deterministic ordinary differential equation (ODE) velocity field that drives the probability flow directly.
Schrödinger Bridges \citep{de2021diffusion, vargas2021solving, shi2023diffusion, tong2023simulation, tong2023improving} generalize diffusion processes to arbitrary endpoint distributions and establish deep connections with Optimal Transport (OT) \citep{bonnemain2020schrodinger, mallasto2022entropy, benamou2000computational}, and are often interpreted as entropy-regularized variants of classical probability mass transport.
More recently, the stochastic interpolants framework \citep{albergo2022building, albergo2023stochastic, albergo2023stochastic_data} has been proposed to unify these approaches by formalizing the necessary conditions to interpolate between arbitrary distributions. 

The question motivating our work arose in the following setup: 
given a joint distribution $p(\bu)$ learned by a generative model,  
we can construct, at inference time, for any partition $U=X\times Y$ the mapping 
$\mathsf{B}_{\bx \rightleftharpoons \by}: X \xrightleftharpoons[p_\theta(\bx \mid \by)]{p_\theta(\by \mid \bx)} Y$ through the conditionals
\citep{gelman1993characterizing, van2007multiple}. 
We then ask ourselves whether the mapping $\mathsf{B}_{\bx \rightleftharpoons \by}$ satisfies some notation of transport optimality and, if not, 
whether a variant exists that does. 
Two limiting cases provide some intuition. 
If $\mathbf{x}$ and $\mathbf{y}$ are deterministically coupled through $p(\bx,\by)$, $\mathsf{B}_{\bx\rightleftharpoons \by}$ becomes a deterministic bijection, which is inherently optimal under the data distribution. Conversely, when $\bx {\perp\!\!\!\perp}  \by$, the conditionals collapse to the marginals ($p(\mathbf{x} \mid \mathbf{y}) = p(\mathbf{x})$), rendering $\mathsf{B}_{\bx\rightleftharpoons \by}$ completely uninformative.

The answer is given by connecting several known constructions, which we will review in Section \ref{s:review}: 
conditional sampling, where the transport maps of $\mathsf{B}_{\bx\rightleftharpoons \by}$ is realized by
an exponential tilt \citep{aguilar2024unified,liang2026nonparametric}
of the joint distribution 
$p(\bx,\by)e^{\log p(\by_0'\given\bx,\by)}$ by the likelihood of an observation $\by_0'$ of the $\by$-block \citep{dhariwal_guidance_cosine, chung2023dps}, 
while $\pi_\eps  \propto  p(\bx,\by)e^{-\frac{c(\bx,\by)}{\eps}}$ is also a solution to the Entropic OT (EOT) problem up to a renormalization of the potentials to restore the prescribed marginals.
In Section \ref{s:theory} we will formalize this relationship, showing that \textit{any} exponentially-tilted diffusion model solves an exact EOT problem between shifted marginals, and we quantify the relation to classical EOT.

This rather theoretical point has a useful practical consequence: 
by training a \textit{single diffusion model} on the joint distribution $p(\bu)$, we can realize at inference time a variety of transport plans satisfying optimality constraints,
parametrized by a reward function $c(\bx, \by)$ and the temperature parameter $\eps$.
In fact, we will show that such construction interpolates through the temperature parameters between known OT plans. 

Finally, in Section~\ref{s:experiments}, we validate our framework across diverse chemical and biological domains. 
Leveraging the flexibility to adjust the reference joint distribution and the inference-time potential, 
we achieve strong empirical performance across tasks such as molecular translation between toxic and non-toxic compounds, 
single-cell dynamics prediction, and transition path sampling in molecular dynamics.

\section{Conditional sampling as exponential tilting}
\label{s:review}

\subsection{Optimal transport as a tilted reference coupling}
\label{ss:ot-tilt}

Let $\mu\in\mathcal P(X)$, $\nu\in\mathcal P(Y)$ be probability measures on Polish spaces $X$ and $Y$, respectively,
$R\in\mathcal P(X\times Y)$ a reference measure, and $\Pim$ the set of all the couplings between $\mu$ and $\nu$.
 The \emph{static Schr\"odinger bridge} with reference $R$ refers to the constrained KL-minimization problem \citep{chen2021stochastic}
\begin{equation}
\label{eq:sb-static}
  \pi^\star=\argmin_{\pi\in\Pim}\KL(\pi\,\Vert\,R)~.
\end{equation}
Its minimizer is unique and factorises as 
\begin{equation}
\label{eq:schrod-sol}
  \pi^\star(\bx,\by)=f(\bx)\,g(\by)\,R(\bx,\by)~,
\end{equation}
with $f,g\ge0$ satisfying the marginal constraints $\int\pi^\star\,d\by=\mu$,
$\int\pi^\star\,d\bx=\nu$ \citep{leonard2013survey, cuturi2013sinkhorn}.
It is well-known that Schrödinger bridges can be framed as Entropy-Regularized Optimal Transport (EOT). Namely, 
for a cost $c:X\times Y\to\R_{\ge0}$ and a parameter $\eps>0$, the following minimization problem 
\begin{equation}
\label{eq:eot}
  \pi^{\star}_\eps=\argmin_{\pi\in\Pim} \big[ \inner{c}{\pi}+\eps\,\KL(\pi\,\Vert\,\prodref) \big]~,
\end{equation}
where $\inner{c}{\pi}=\int c\,d\pi$
is the expected transport
cost under the coupling $\pi$,
is exactly \eqref{eq:sb-static} with the exponentially-tilted product reference
$R=\prodref\,e^{-c/\eps}$ \citep{gabriel2019computational}.

\subsection{Diffusion models and Tweedie's identity}
\label{ss:diffusion-prelim}

We develop upon the variance-preserving (VP) convention \citep{ho2020denoising,song2020score}
and denote the joint state $\bu=(\bx,\by) \in U = X\times Y$. The forward SDE
\begin{align}
\label{eq:vp-sde}
  d\bu_t&=-\tfrac12\,\beta_t\,\bu_t\,dt+\sqrt{\beta_t}\,d\bW_t,
    &t&\in[0,T]~,
\end{align}
integrates into the closed-form Gaussian transition kernels
\begin{align}
\label{eq:vp-marginal}
p(\bu_t\given\bu_0)&=\N(\bu_t;\alpha_t\bu_0,\sigma_t^2\bI)~,
  &\alpha_t&=e^{-\frac12\int_0^t\beta_s\,ds}~, &\sigma_t^2&=1-\alpha_t^2~,
\end{align}
with
$\alpha_0=1$ and $p_T\approx\N(\bzero,\bI)$.  
Sample generation is achieved by reversing the SDE in \eqref{eq:vp-sde}
\citep{anderson1982reverse,song2020score}
\begin{align}
\label{eq:vp-reverse-sde}
  d\bu_t&=\left[\tfrac12\beta_t\bu_t+\beta_t\grad_{\bu_t}\log p_t(\bu_t)\right]dt+\sqrt{\beta_t}d\overline{\bW}_t,
    &t&\in[0,T]~,
\end{align}
whose only
learned ingredient is the score $\bs_\theta(\bu_t,t)\approx\grad_{\bu_t}\log p_t(\bu_t)$. 
Tweedie's identity \citep{efron2011tweedie} relates the score to the denoising posterior $p_{0\mid t}(\bu_0\given\bu_t)$.
Its first two moments are
\begin{align}
\label{eq:tweedie}
  \uhat_0(\bu_t)&\equiv\E[\bu_0\given\bu_t]=\frac{\bu_t+\sigma_t^2\bs_\theta(\bu_t,t)}{\alpha_t}~,
  &\Sigma_{0\mid t}&\equiv\mathrm{Cov}[\bu_0\given\bu_t]=\frac{\sigma_t^2}{\alpha_t}\grad_{\bu_t}\uhat_0(\bu_t)~.
\end{align}

\subsection{Conditional sampling is a tilt of the score}
\label{sec:cond-sampling}

A measurement $\by_0\sim p(\by_0\given\bx_0)$ is an observation of the clean signal
$\bx_0$. 
Conditional sampling amounts to constraint
the generative reverse process to recover a prescribed value $\by_0=\by_0'$
from the noised state $\bu_t$.
The exact target is the conditional score
of the full state, $\grad_{\bu_t}\log p(\bu_t\given\by_0')$, and applying $\grad_{\bu_t}\log$ on both sides of Bayes' rule on the joint
posterior,
\begin{align}
    p(\by_0'\given\bu_t)=\frac{p(\bu_t\given\by_0')\,p(\by_0')}{p_t(\bu_t)},
\end{align}
we recover the unconditional score with a guidance term correction
\begin{equation}
\label{eq:bayes-tilt}
    \grad_{\bu_t}\log p(\bu_t\given\by_0')
    =\grad_{\bu_t}\log p_t(\bu_t)
    +\grad_{\bu_t}\log p(\by_0'\given\bu_t)~,
\end{equation}
i.e., conditioning is an exponential tilt of the unconditional joint 
\begin{align}
    p(\bu_t\given\by_0')\propto p_t(\bu_t)e^{\log p(\by_0'\given\bu_t)} \xlongrightarrow{t\to 0} p(\bu_0)e^{\log p(\by_0'\given\bu_0)}~.
\end{align}

\paragraph{Guidance from the joint.} 
Marginalizing the guidance factor over the clean state $\bu_0$ 
we have
\begin{equation}
\label{eq:guidance-integral}
\begin{aligned}
  p(\by_0'\given\bu_t)
  &=\int p(\by_0'\given\bu_0)\;p_{0\mid t}(\bu_0\given\bu_t)\;d\bu_0 \\
  &=\E_{\bu_0\sim p_{0\mid t}(\cdot\given\bu_t)}\!\big[\,p(\by_0'\given\bu_0)\,\big],
\end{aligned}
\end{equation}
with $p(\by_0'\given\bu_0)=\N(\by_0';\by_0,\sigma_y^2\bI)$ for a noisy read-out and
$p(\by_0'\given\bu_0)=\delta(\by_0'-\by_0)$ in the exact case $\sigma_y\!\to\!0$. 
The distribution $p_{0\mid t}(\bu_0\given\bu_t)$ is generally unknown, since it would amount to run the full denoiser diffusion process, but can be approximated using
Tweedie's formulas \eqref{eq:tweedie} by applying the matching of the first two momenta, $p_{0\mid t}(\bu_0\given\bu_t) \simeq \N(\bu_0; \uhat_0, \Sigma_{0|t} )$ 
and it follows that $p(\by_0'\given\bu_t)\simeq \N(\by_0'; \yhat_0, \Sigma_{0|t}^{\by\by} + \sigma_y^2 \bI_\by)$.
Computing the score
\begin{align}
\nabla_{\bu_t}\log p(\by_0'\given\bu_t) &\simeq (\nabla_{\bu_t} \yhat_0)^\top (\Sigma_{0|t}^{\by\by} + \sigma_y^2 \bI_{\by})^{-1} (\by_0' - \yhat_0) \nonumber\\
&= \frac{\alpha_t}{\sigma_t^2}{\Sigma}_{0|t}^{\bu\by}(\Sigma_{0|t}^{\by\by} + \sigma_y^2 \bI_{\by})^{-1}  (\by_0' - \yhat_0) ~.
\end{align}
Thus, we see that for the known block, in the limit $\sigma_y \to 0$ the process reduces to the exact forward noising.
This construction, although framed here as a conditional sampling method, has been derived by \citet{boys2024tmpd} in the context of inverse problems \citep{tarantola2005inverse, stuart2010inverse}. Further constructions 
make specific assumptions about the approximation of the denoising posterior $p_{0|t}$ \citep{lugmayr2022repaint, chung2023dps, chung2022mcg, song2023pseudoinverse}.

\subsection{Exponential tilting as common framework}
\label{sec:mech}

\begin{wrapfigure}{r}{0.5\textwidth}
\vspace{-0.2cm}
  \centering
  \includegraphics[width=\linewidth]{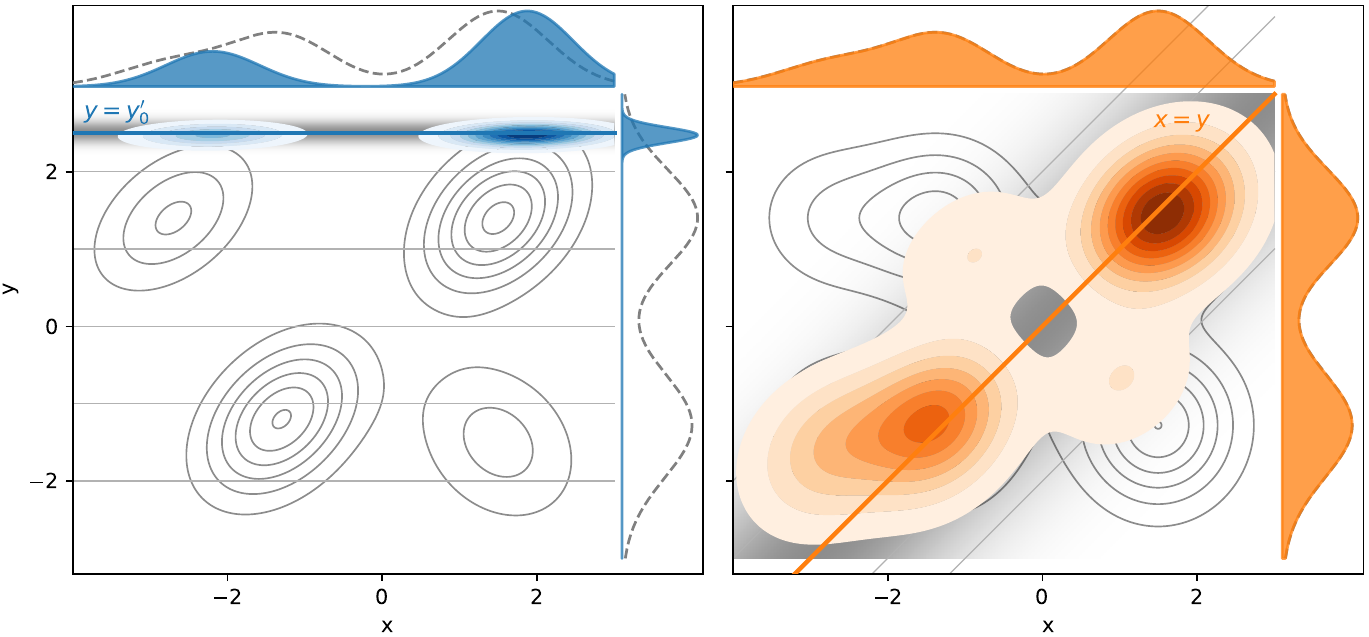}
\caption{\small{Left: conditional sampling with the potential $V=\lVert\by-\by_0'\rVert^2/2\sigma_y^2$. 
Right: EOT solution for $c(\bx,\by)=\lVert\bx-\by\rVert^2$. 
  Dashed curves are the reference marginals, the gray area is the potential.}}
  \label{fig:foliation}
\end{wrapfigure}
Thus, we have seen that an exponential tilt of the form 
\begin{equation}
\label{eq:general-tilt}
  q(\bu)\;\propto\;\pdata(\bu)\,e^{-V(\bu)}~,
\end{equation}
realized both the transport maps of $\mathsf{B}_{\bx \rightleftharpoons \by}: X \xrightleftharpoons[p_\theta(\bx \mid \by)]{p_\theta(\by \mid \bx)} Y$  for $V=-\log p(\by_0'|\bu)$, as well as a solution of the 
EOT problem with $V = c(\bu)/ \eps$. 
Generating samples is also unified by the same techniques, based on Doob $h$-transform \citep{rogers2000diffusions, sarkka2019applied, nguyen2025h},
which states that the reverse SDE for the distribution \eqref{eq:general-tilt} is guided by the
modified score  $\bs_\theta(\bu_t,t)+\grad\log h_t(\bu_t)$ with
\begin{align}
\label{eq:h-def}
  h_t(\bu)&=\E_{\bu_0\sim p_{0\mid t}(\cdot\mid \bu)}\!\big[e^{-V(\bu_0)}\big]\\
  &\simeq\;\int e^{-V(\bu_0)}\,\N(\bu_0;\uhat_0,\Sigma_{0\mid t})\,d\bu_0~,\nonumber
\end{align}
where we have again approximated the denoising posterior by its first two moments,
$p_{0\mid t}(\bu_0\given\bu_t)\simeq\N(\bu_0;\uhat_0,\Sigma_{0\mid t})$.
Explicit expressions for $h_t(\bu)$ can be found by expanding the potential around the Tweedie's mean $\hat\bu_0$.

Figure \ref{fig:foliation} shows an example of how choosing a potential on the joint space (gray ares) gives rise to both conditional sampling (delta on $\by_0'$) and optimal transport (marginals are preserved). 
In the next section we will formalize this connection and show that these two constructions are not merely related, but
that an exponentially-tilted unconditional model is indeed a realization of entropic optimal transport.

\section{Data-Regularized Optimal Transport}
\label{s:theory}

In this section we formalize the 
intuition developed in the previous section, namely, that various (optimal) transport problems are solved simply by 
a diffusion model of the joint distribution using only score matching methods. 
In the following,
let $\bx\in X$ and $\by\in Y$ have joint $\pdata(\bx,\by)$ with marginals
$\mu(\bx)=\int\pdata\,d\by$ and $\nu(\by)=\int\pdata\,d\bx$, and let
$c:X\times Y\to\R_{\ge0}$ be a cost, 
whose form can be either
known explicitly at inference time 
or modeled through as a separately learned surrogate oracle $\hat c=c_\phi(\bx,\by)$.
\begin{definition}[Data-regularized exponential tilt]
Given a temperature parameter $\eps>0$, the data-regularized exponential tilt of $\pdata$ is defined as
\begin{align}
    \label{eq:tilt}
  \pi_\eps(\bx,\by) &= \frac{1}{Z_\eps}\,\pdata(\bx,\by)\,e^{-c(\bx,\by)/\eps}~,
  &Z_\eps&=\int \pdata(\bx, \by)e^{-c(\bx,\by)/\eps}~.
\end{align}
\end{definition}
Our first result shows that this construction is the solution to an OT problem.
\begin{proposition}
\label{prop:variational}
For any cost $c$ and any $\eps>0$, the plan \eqref{eq:tilt} is the unique
minimizer of the data-referenced free energy
\begin{align}
\label{eq:Jp}
  J_p(\pi) &= \inner{c}{\pi} + \eps\,\KL(\pi\,\Vert\,\pdata)~,
  &\pi_\eps&=\argmin_{\pi\in\mathcal P(X\times Y)} J_p(\pi)~.
\end{align}
The marginals $\mu_\eps,\nu_\eps$ admit the closed form
\begin{align}
\label{eq:drifted-marginals}
  \mu_\eps(\bx)&=\frac{1}{Z_\eps}\,\mu(\bx)\,e^{-\varphi_\eps(\bx)/\eps}~,
  &\nu_\eps(\by)=&\frac{1}{Z_\eps}\,\nu(\by)\,e^{-\psi_\eps(\by)/\eps}~,
\end{align}
where 
\begin{align}
\label{eq:conditional-free-energy}
  \varphi_\eps(\bx)&\equiv-\eps\log\E_{\by\sim p(\cdot\mid\bx)}\!\big[e^{-c(\bx,\by)/\eps}\big]~,
  &\psi_\eps(\by)&\equiv-\eps\log\E_{\bx\sim p(\cdot\mid\by)}\!\big[e^{-c(\bx,\by)/\eps}\big]~.
\end{align}
\end{proposition}
\begin{proof}
    The optimality of the plan \eqref{eq:tilt} with respect to $J_\eps$ follows simply from the solution of \eqref{eq:eot} by replacing $\mu\otimes\nu$ with $p(\bx,\by)$. However, for completeness we review the argument of the proof. The optimal solution is a stationary point of the Lagrangian 
\begin{equation}
    \mathcal{L}(\pi, \lambda) = J_p(\pi) + \lambda \left( \int \pi(\mathbf{x},\mathbf{y}) d\mathbf{x}d\mathbf{y} - 1 \right).
\end{equation}
where we introduce a Lagrange multiplier $\lambda$ to enforce the constraint that $\pi$ is a probability distribution.
Taking the functional derivative of $\mathcal{L}$ with respect to $\pi$ yields the Euler--Lagrange equation
\begin{equation}
    \frac{\delta \mathcal{L}}{\delta \pi} = c(\mathbf{x},\mathbf{y}) + \epsilon \left( \log \frac{\pi(\mathbf{x},\mathbf{y})}{p(\mathbf{x},\mathbf{y})} + 1 \right) + \lambda = 0~.
\end{equation}
Solving for $\pi$ yields
\begin{equation}
    \pi(\mathbf{x},\mathbf{y}) = p(\mathbf{x},\mathbf{y}) \cdot e^{(-\lambda-\epsilon)/\epsilon} \cdot e^{-c(\mathbf{x},\mathbf{y})/\epsilon} \;\propto\; p(\mathbf{x},\mathbf{y}) e^{-c(\mathbf{x},\mathbf{y})/\epsilon},
\end{equation}
proving our claim. 
To derive the explicit expression for the marginal $\mu_\epsilon(\mathbf{x})$ we marginalize the tilted joint distribution \eqref{eq:tilt}. Recalling that $\mu(\bx)$ is the marginal for $p(\bx,\by)$, we have
\begin{align*}
    \mu_\epsilon(\mathbf{x}) 
    &= \frac{\mu(\mathbf{x})}{Z_\epsilon}\int p(\mathbf{y}\mid\mathbf{x})e^{-c(\mathbf{x},\mathbf{y})/\epsilon}\,d\mathbf{y} \\
    &= \frac{\mu(\mathbf{x})}{Z_\epsilon} \, \mathbb{E}_{\mathbf{y}\sim p(\cdot\mid\mathbf{x})}\!\big[e^{-c(\mathbf{x},\mathbf{y})/\epsilon}\big]~,
\end{align*}
which yields \eqref{eq:drifted-marginals} (similarly for $\nu_\eps$) as claimed.
\end{proof}
While the proof is a straightforward extension of well-known arguments in the literature, the implication of the result from the point of view of generative modeling is however quite far-reaching: 
relaxing the marginal constraints, any exponentially-tilted diffusion model trained on the joint distribution $\pdata$ is a solution to an entropic optimal transport problem with reference $\pdata$,
with each drifted marginal being the data marginal exponentially tilted by
its conditional free energy. 
The conditional free energies $\varphi_\eps,\psi_\eps$ also appears in the KL-regularized RLHF formalism
\citep{levine2018reinforcement, rafailov2023direct}; there, however, one normalizes
per conditioning variable ($Z(\bx)=\int \pdata(\by\mid\bx)e^{-c/\eps}d\by$),
which pins the input marginal $\mu$ and drifts only the conditional. 
In our case both marginals drift and admit
the closed form \eqref{eq:drifted-marginals} \citep{richemond2017short}.

The next result quantifies the deviation from the classical bridge.
\begin{proposition}
\label{prop:pmi}
Let $\PMI(\bx,\by)=\log\frac{\pdata(\bx,\by)}{\mu(\bx)\nu(\by)}$ be the pointwise mutual
information of the data. 
\begin{table}[t]
  \centering
  \small
  \setlength{\tabcolsep}{4pt}
  \renewcommand{\arraystretch}{1.3}
  \begin{tabular}{@{}ll l l ll@{}}
    \toprule
    \textbf{Reference} & \textbf{Marginals} & \textbf{Coupling} 
      & $\boldsymbol{\eps\!\to\!\infty}$ & $\boldsymbol{\eps\!\to\!0}$ \\
    \midrule
    $\prodref$ & free & classical tilt $(\prodref)\,e^{-c/\eps}$
      & product & $A_{c^\star}$ \\
    $\prodref$ & $(\mu,\nu)$ & classical EOT / SB $\pi^\eps_{\mathrm{SB}}$
      & product & M-K OT$(\mu,\nu)$ \\
    $\pdata$ & free & \textbf{data-regularized tilt} $\pi_\eps\propto \pdata\,e^{-c/\eps}$
      & SBalign & $A^{\text{supp} p}_{c^\star}$  \\
    $\pdata$ & $(\mu,\nu)$ & \textbf{data-regularized bridge} $\pi^{\mathrm{SB}}_\eps[\pdata]$
      & SBalign
      & M-K OT$(\mu,\nu)$ \\
    \bottomrule
  \end{tabular}
  \caption{Four transport plans, organised by reference process and marginal constraint, with the two $\eps$-limits. All four transport plans minimize
  $J_\eps$ with the respective reference $R$ and marginal constraint. Known transport plans are recovered as temperature limits. 
  }
  \label{tab:ot-grid}
\end{table}
Then 
\begin{equation}
\label{eq:Jp-decomp}
    \inner{c}{\pi}+\eps\,\KL(\pi\Vert \pdata)=
    \inner{c}{\pi}+\eps\,\KL(\pi\Vert \prodref)
  -\eps\,\E_\pi[\PMI(X,Y)]~.
\end{equation}
\end{proposition}
\begin{proof}
Taking the expectation $\E_\pi$ on both side of the equality
$\log\frac{\pi}{\pdata}=\log\frac{\pi}{\prodref}-\PMI$ and taking $\E_\pi$ it follows that 
\begin{equation}
\label{eq:pmi-identity}
  \KL(\pi\,\Vert\,\pdata) = \KL(\pi\,\Vert\,\prodref) \;-\; \E_\pi[\PMI]~,
\end{equation}
from which \eqref{eq:Jp-decomp} follows. 
\end{proof}
Thus, the data-regularized tilt is classical entropic OT plus a term $\eps\E_\pi[\PMI]$
that quantifies the correlation already present in the data. 
The temperature $\eps$ controls the trade-off between the cost optimization and the closeness to the prior $\pdata$, and it can be
tuned at inference time without retraining the model. The next result characterizes the two limits of the tilt.
\begin{corollary}
\label{cor:tilt-limits}
The data-regularized transport plan \eqref{eq:tilt} interpolates through the temperature dial $\eps$ between
the SBalign map of \citet{somnath2023aligned} and the minimum-cost slice of the data support 
$A_{c^\ast}\equiv \{(\bx,\by)\in\operatorname{supp}\pdata \ | \ c(\bx,\by)=c^\star \equiv \min c\}$
\begin{align}
A_{c^\ast} = \argmin_{\pi\in\cP(X\times Y)}\inner{c}{\pi} \xleftarrow[0 \leftarrow\eps]{} 
  \pi_\eps[\pdata]\xrightarrow[\eps\to\infty]{}\;
  \argmin_{\pi\in\cP(X\times Y)}\KL(\pi\Vert\pdata)=\pdata\ \ (\text{SBalign}).
\end{align}

\end{corollary}
\begin{wrapfigure}{r}{0.7\textwidth}
  \centering
  \vspace{-0.2cm}
  \includegraphics[width=0.97\linewidth]{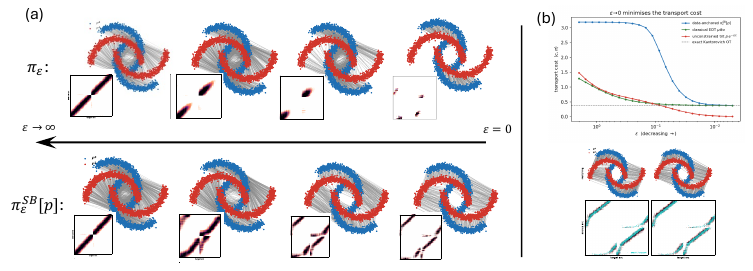}
  \caption{{\small(a) Both $\pi_\eps$ and $\pi_\eps^{\text{SB}}[p]$ reduce for $\eps\to\infty$ to SBalign, which matches the double moons by a rotation of $90$ degrees. $\pi_\eps^{\text{SB}}[p]$ for $\eps\to0$ reduces to the classical OT solution (b), while $\pi_\eps$ select the subset of such solution that has minimum cost (here almost 0).}}
  \label{fig:dial}
  \vspace{-0.2cm}
\end{wrapfigure}
The result above follows simply from the fact that $\pi_\eps$ is an EOT map $\forall\eps$ according to Prop.~\ref{prop:variational}, it remains so also in the limit $\eps\to \infty$, and it therefore coincides with the SBalign map of \cite{somnath2023aligned}. 
As $\eps\to0$ the cost dominates over the prior and the plan collapses onto the minimum-cost slice of the data support.

If preserving the marginals is desired constraint, it can be achieved in a data-regularized fashion by applying the IPFP algorithm to 
our solution \eqref{eq:tilt}. Precisely, we have
\begin{definition}
\label{def:SB}
The \emph{data-regularized Schrödinger bridge} is the reprojection onto the
prescribed marginals of the tilt $\pi_\eps$
\begin{equation}
\label{eq:reproj}
  \pi^{\mathrm{SB}}_\eps[\pdata] = \argmin_{\pi\in\Pim}\big[
  \inner{c}{\pi}+\eps\,\KL(\pi\Vert \pdata) \big]
  = \reproj_{(\mu,\nu)}\!\big(\pi_\eps(\bx,\by)\big)~,
\end{equation}
which is computed by iterative proportional fitting (IPFP).
\end{definition}

The novelty here is not so much the definition of the bridge itself, but 
the fact how it can be trained, namely, by taking a single score-based model trained on the joint distribution $\pdata$ and then applying the IPFP algorithm to it to impose the marginal constraint.
Moreover, the limit $\eps\to\infty$ of the bridge coincides again with the SBalign plan of \citet{somnath2023aligned}.
\begin{corollary}
\label{cor:bridge-limits}
The bridge \eqref{eq:reproj} interpolates through the temperature dial two classical plans
\begin{align}
  (\text{MK OT}) \ \argmin_{\pi\in\Pim}\inner{c}{\pi} \xleftarrow[0\leftarrow \eps]{} 
  \pi^{\mathrm{SB}}_\eps[\pdata]\xrightarrow[\eps\to\infty]{}\;
  \argmin_{\pi\in\Pim}\KL(\pi\Vert\pdata)=\pdata\ \ (\text{SBalign}).
\end{align}
\end{corollary}
While the proof is straightforward and it simply amounts to reading off the dominant term of the free energy $J_\eps$
with marginal constraints on $\Pi(\mu, \nu)$, the implication is quite interesting: our data-regularized bridge 
is constructed by training a single score-based model on the joint distribution $\pdata$, and then applying the IPFP algorithm to it to impose the 
marginal constraint (which is a standard algorithm), and it interpolates between two classical plans: the Kantorovich optimal transport plan for $(\mu, \nu)$ at $\eps \to 0$ and the SBalign plan at $\eps \to \infty$.

\begin{figure}[t]
  \centering
  \includegraphics[width=\linewidth]{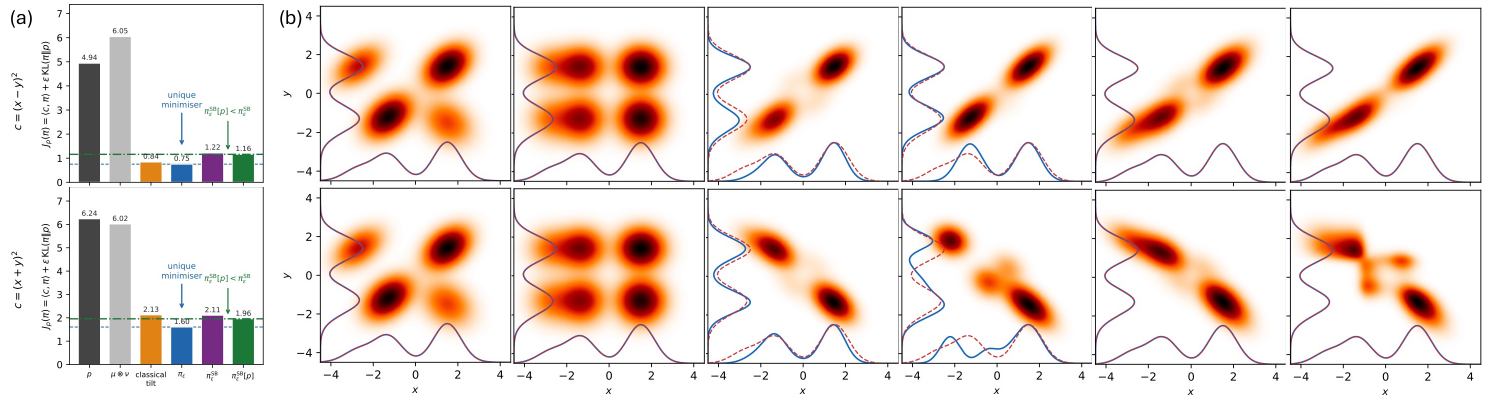}
  \caption{Transport plans on a GMM distribution with different costs. (a) The data-regularized
  tilt $\pi_\eps$ is the unique minimizer of $J_\eps$ (dashed line;
  Prop.~\ref{prop:variational}). When the distribution and the cost are misaligned, the data-regularized
  transport plans retain features of both, while the classical ones focus more on the cost minimizing regions. }
  \label{fig:propositions}
\end{figure}
Figure~\ref{fig:propositions} shows the transport plans as heatmaps for
a GMM distributions and two costs $c=(x\pm y)^2$. 
Especially where the cost is misaligned with the distribution, the data-regularized plans $\pi_\eps$ and $\pi^{\mathrm{SB}}_\eps[\pdata]$ tend to place
more mass in high-cost regions of the original distribution than the classical plans. 
Moreover, we see that $\pi_\eps$ always minimizes the data-referenced free energy $J_p$ (Prop.~\ref{prop:variational}), and that the data-regularized bridge $\pi^{\mathrm{SB}}_\eps[\pdata]$ is more optimal with respect to $J_p$.

\section{Experiments}
\label{s:experiments}

\subsection{Molecular Bridges on Tox21}
\label{ss:detox}

We begin by constructing a bridge between unpaired distributions from the learned joint distribution. We consider toxicity endpoints from the Tox21 dataset \citep{huang2017editorial}, labeling a molecule as toxic if it is positive for any endpoint. We train a model on the joint distribution 
$p(\bx, \by)$, where $\bx$ and $\by$ denote the 512-dimensional CDDD latent space vectors \citep{winter2019learning} of toxic and non-toxic compounds, respectively.
We train an external oracle $\mathsf{O}:\mathbb{R}^{512}\rightarrow \mathbb{R}^2$, 
implemented as an MLP classifier in CDDD space with two hidden layers of 256 and 128 units, dropout 
0.3, trained for 40 epochs with BCE loss and no early stopping (on the held-out test split: accuracy = 0.74, F1 = 0.64, ROCAUC = 0.75) \citep{bordyuh2025exact}. 
We benchmark models across four joint distributions with increasing correlation structure: (1) $p_{\text{rand}}$, which randomly pairs toxic and safe molecules; (2) $p_{p=\frac{1}{2}, K=64}$, which pairs $\mathbf{x}$ with probability $p=\frac12$ to either a random $\mathbf{y}$ or sampled uniformly from its $K=64$ nearest CDDD neighbors; (3) $p_{p=1, K=64}$, which only pairs $\mathbf{x}$ with its $K=64$ nearest CDDD neighbors; and (4) $p_{\text{miniOT}}$, which applies minibatch OT during training. 
For the detoxing task, given a molecule $\bx$, a molecule $\by$ is generated from the learned distribution tilted with the exponential factor $e^{-|\bx-\by|^2/\eps}$ 
to enforce chemical similarity according to the methods reviewed in Section \ref{s:review}. 
For comparison, we include the bridges obtained by marginal distribution reprojection (Definition \ref{def:SB}). For these, we learn a parametrized dual potential 
\citep{seguy2017large, pooladian2021entropic} on the train dataset, and used the same sampling techniques for generation at inference time.
\begin{wrapfigure}{r}{0.7\textwidth}
    \centering
    \includegraphics[width=\linewidth]{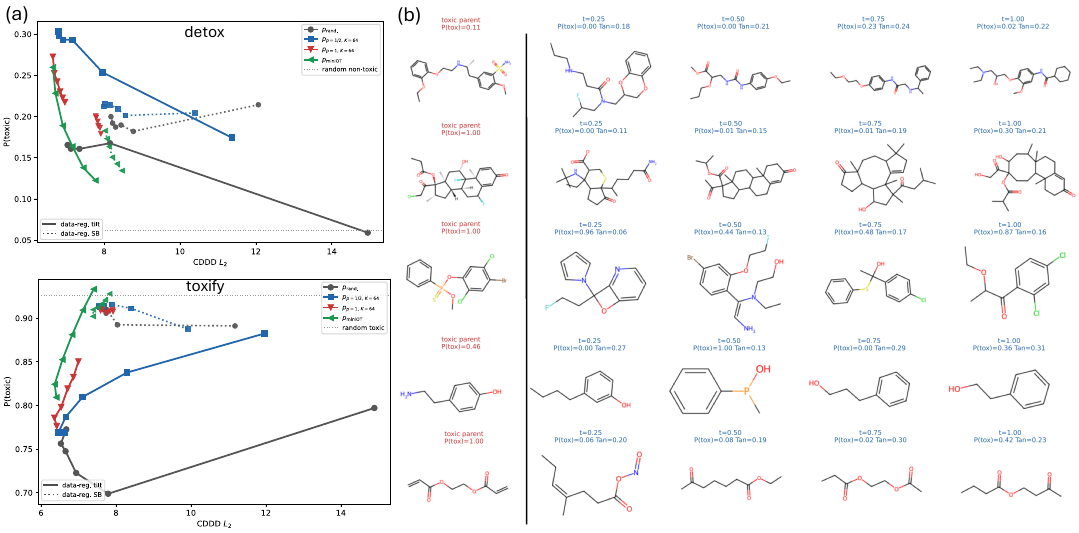}
    \caption{\small{Detoxification and toxification on Tox21 for various transport plans. The temperature dial $1/\eps$ spans left to right. (b) Examples of detoxification trajectories in CDDD space for a given toxic parent.}}
    \label{f:tox21}
\end{wrapfigure}
Figure \ref{f:tox21}a shows that the data-regularized plans span a Pareto front through the temperature $\eps$, where an increase in correlation in the underlying distribution helps
the generation task, while the reprojected SB plans fail to generate similar analogs and all collapse to the same toxicity distribution.
Figure \ref{f:tox21}b shows examples of non-toxic molecules generated from toxic compounds from the test set under the $p_\text{miniOT}$ plan. These are chemically close to their toxic parent (we report the Tanimoto distance) and manage to significantly decrease the predicted toxicity. 

\subsection{Property-guided de-novo molecular generation}
\begin{figure*}[t!]
    \centering
    \includegraphics[width=\linewidth]{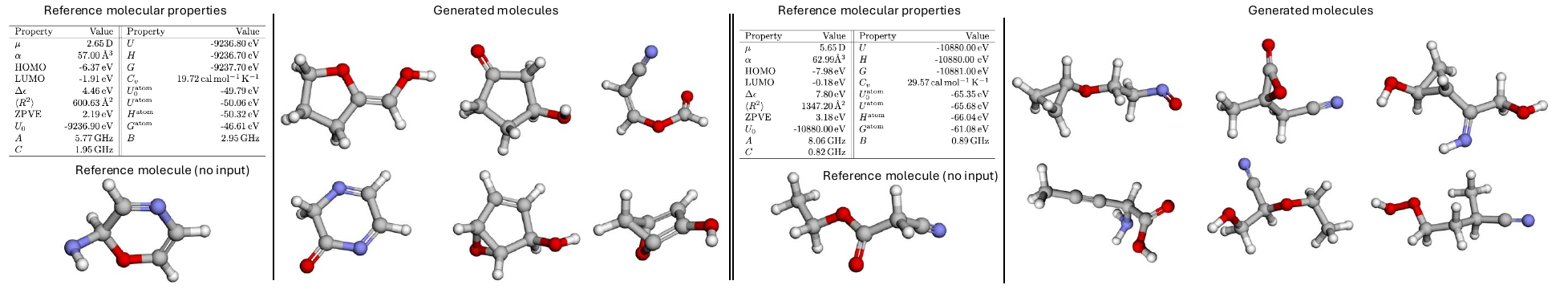}
    \caption{Examples of conditional sampling of molecule satisfying all 19 of the quantum mechanical properties.}
    \label{fig:properties2mol}
\end{figure*}
\begin{wrapfigure}{r}{0.25\columnwidth}
\vspace{-0.3cm}
    \centering
    \includegraphics[width=0.24\columnwidth]{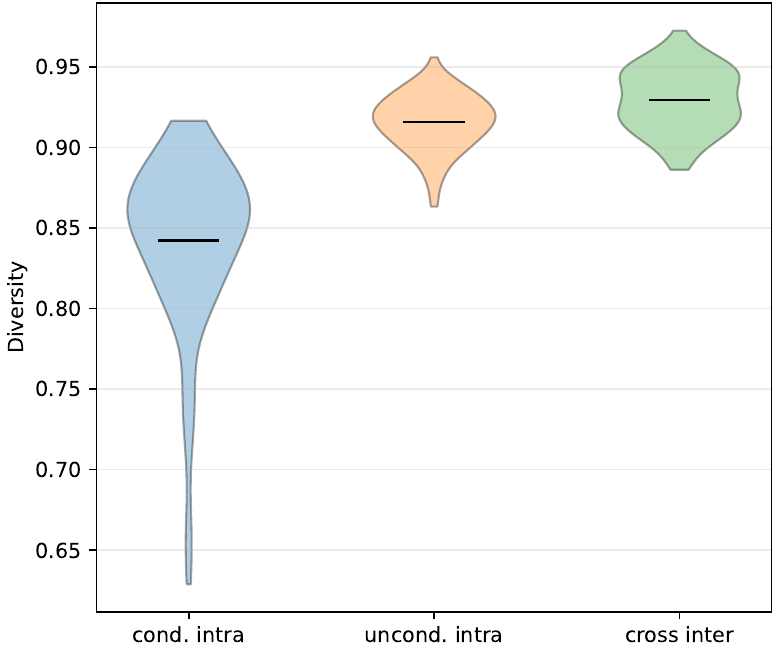}
    \caption{{\small Tanimoto diversity between generated compounds.}}
    \label{fig:diversity}
    \vspace{-0.4cm}
\end{wrapfigure}
As a further application and to showcase that the optimality does not require $\dim X =\dim Y$ (which must be the case when training a standard SB) we consider the problem of molecule generation together with its quantum properties. Namely, let $\bx$ be the 3D structure of a small molecule (3D positions, 2D graph) and $\by$ be a collection of quantum molecular properties. We focus on the QM9 dataset \citep{Ramakrishnan2014}, which provides 19 different quantum properties. 
We train a variant of the EQGAT GNN \citep{le2022equivariant}, equipped with an extra head for the property predictions. 
We consider the conditional sampling task $p_\theta(\bx | \by)$, namely, the molecular properties $\by$ are the fixed endpoints for the generative process of a suitable molecular structure $\bx$. Figure \ref{fig:properties2mol} shows two such examples.
For each, we fix the full set of property values taken from a reference molecule in the held-out test set and use them to guide the inpainting procedure, generating six candidate molecules.
Although the reference molecules are shown for illustration, the model has access only to their properties during inference.
Notably, the generated structures recover salient features of the references: in the left panel, most samples contain ring or cyclic motifs, whereas in the right panel they display elongated structures, likely required to satisfy the higher dipole moment constraint.
To quantify this qualitative observation, we generate 100 sets of property-conditioned molecules, $\cB_{\text{cond}}$ and 100 unconditioned sets,  $\cB_{\text{uncond}}$. Each set for a given $\by$ contains 10 samples. Figure \ref{fig:diversity} reports the similarity intra-set similarities $s(\cB_{\text{cond}}, \cB_{\text{cond}})$ (blue) and $s(\cB_{\text{uncond}}, \cB_{\text{uncond}})$ (orange), as well as the inter-set similarity $s(\cB_{\text{cond}}, \cB_{\text{uncond}})$ (green). Diversity is measured as $s(\bx_1, \bx_2)=1-t(\bx_1, \bx_2)$, where $t(\bx_1,\bx_2)$ denotes the Tanimoto distance between two molecules $\bx_{1,2}$. 
As expected, conditioned sets exhibit lower diversity than unconditioned ones, reflecting the structural constraints imposed by enforcing the target molecular properties.

\subsection{Single-Cell Perturbation Prediction}
\label{ss:single_cells}

Predicting single-cell across various genetic or chemical perturbations is a fundamental question in biology. 
A major challenge is that single-cell perturbations are destructive in nature, and it is not possible to
measure the control and perturb profile of the same cell. 
Thus, the prediction task is inherently one of matching unpaired distributions \citep{liberali2014hierarchical, bunne2023learning}.
In this experiment, we apply our method to the Adamson CRISPR knockout dataset \citep{adamson2016multiplexed}, which
collects gene expression profiles (5000 genes) for 87 single gene perturbations, represented by the averaging hundreds of single cells.

\begin{figure}[t!]
  \centering
  \begin{minipage}[b]{0.50\textwidth}
    \centering
    \includegraphics[width=\linewidth]{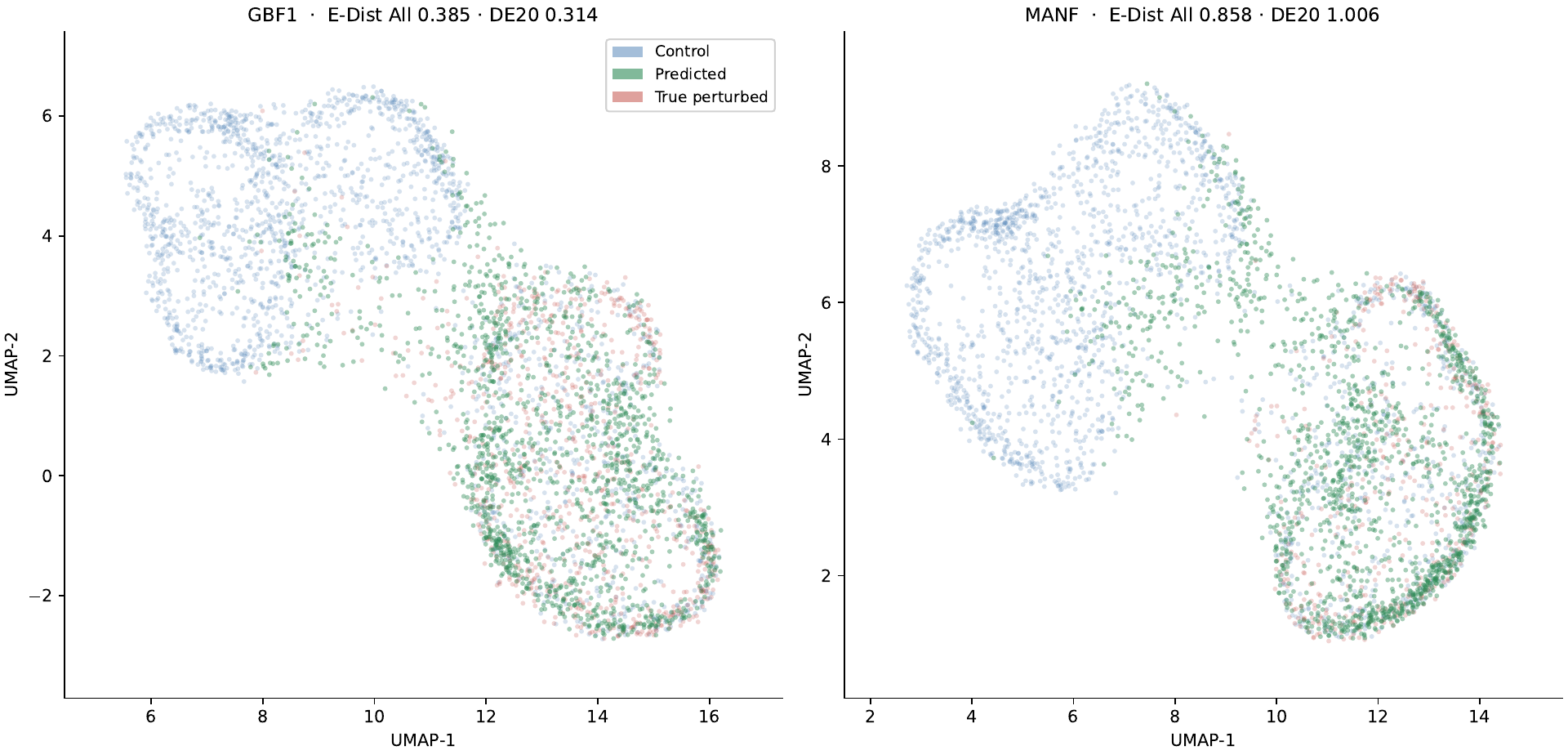} 
    \captionof{figure}{{\small UMAP visualizations of the top 50 shifted genes of the control, perturbed generated and true perturbed cell populations.}}
    \label{fig:trajectory}
  \end{minipage}
  \hfill 
  \begin{minipage}[b]{0.48\textwidth}
    \centering
    {\small
    \begin{tabular}{lccc}
    Method & ED All ($\downarrow$)     & ED DE20 ($\downarrow$)     \\
    \hline
    GRAPE ${}^\ast$                     & $0.79 \pm 0.05$          & $0.75 \pm 0.06$                \\
    GEARS  ${}^\ast$                     & $0.87 \pm 0.13$          & $0.79 \pm 0.12$                  \\
    GraphVCI  ${}^\ast$                  & $1.32 \pm 0.98$          & $2.45 \pm 0.24$                  \\
    scGPT  ${}^\ast$                     & $2.14 \pm 0.04$          & $1.26 \pm 0.34$                \\
    Departures ${}^\ast$ & $0.60 \pm 0.12$ & $0.50 \pm 0.19$  \\
    \hline
    Data-reg FM (ours) & $0.75 \pm 0.10$	& $0.70 \pm 0.05$\\
    Prod. FM (ours) & $0.83 \pm 0.14$	& $0.73 \pm 0.05$\\
    \hline
    \end{tabular}
    }
    \captionof{table}{{\small Performance comparison on the Adamson dataset evaluated using E-distance on all genes and top 20 differentially expressed (DE) genes. Values for models 
denoted with ${}^\ast$ are as reported in \citet{chi2026departures}.}}
    \label{t:adamson_edistance}
  \end{minipage}
\end{figure}

We train a joint flow matching model on the joint distribution between the genetic perturbation $G$, the expression profile of a control cell $\bx$ 
and of a perturbed cell $\by$. We consider two joint distributions: $p_{\text{unp}}(\bx, \by|G)$ where cells belonging to the same gene perturbations are 
randomly matched, and $p_{\text{miniOT}}(\bx, \by| G)$ where cells belonging to the same gene perturbations are matched according to mini-batch OT during training. 
The gene perturbation condition is computed by 
constructing a co-expression matrix $\bC \in \mathbb{R}^{87 \times 5000}$ from unperturbed control cells, whose entries $C_{ij} = \rho(\mathbf{x}_i, \mathbf{x}_j)$ denote Pearson correlation coefficients across the $5000$ genes. These features are projected via an MLP onto  an embedding and injected as conditions into the denoising network using FiLM \citep{perez2018film}.
We evaluate our models according to a distribution-aware metric introduced in previous single-cell literature, namely Energy Distance (E-distance).
We compare our joint FM model against several methods, GraphVCI \citep{wu2022predicting},
scGPT \citep{cui2024scgpt}, CPA \citep{lotfollahi2023predicting}
GEARS \citep{roohani2024predicting}, and GRAPE \citep{chi2025grape} and Departures \citep{chi2026departures}. 
The baseline metrics in Table \ref{t:adamson_edistance} are taken from \citet{chi2026departures}, the reported top-performing model to date.
Although exact comparison is not possible due to the fact that the authors did not report the data splits used to evaluate the models, 
our joint model achieves a near state-of-the-art performance with a much simpler design, as Departures learns the conditioning gene regulatory network (GRN) via a foundation model, while we rely purely on the dataset, as explained above. 

\subsection{Molecular Dynamic Simulation Prediction}

\begin{figure}[t!]
    \centering
    \includegraphics[width=\linewidth]{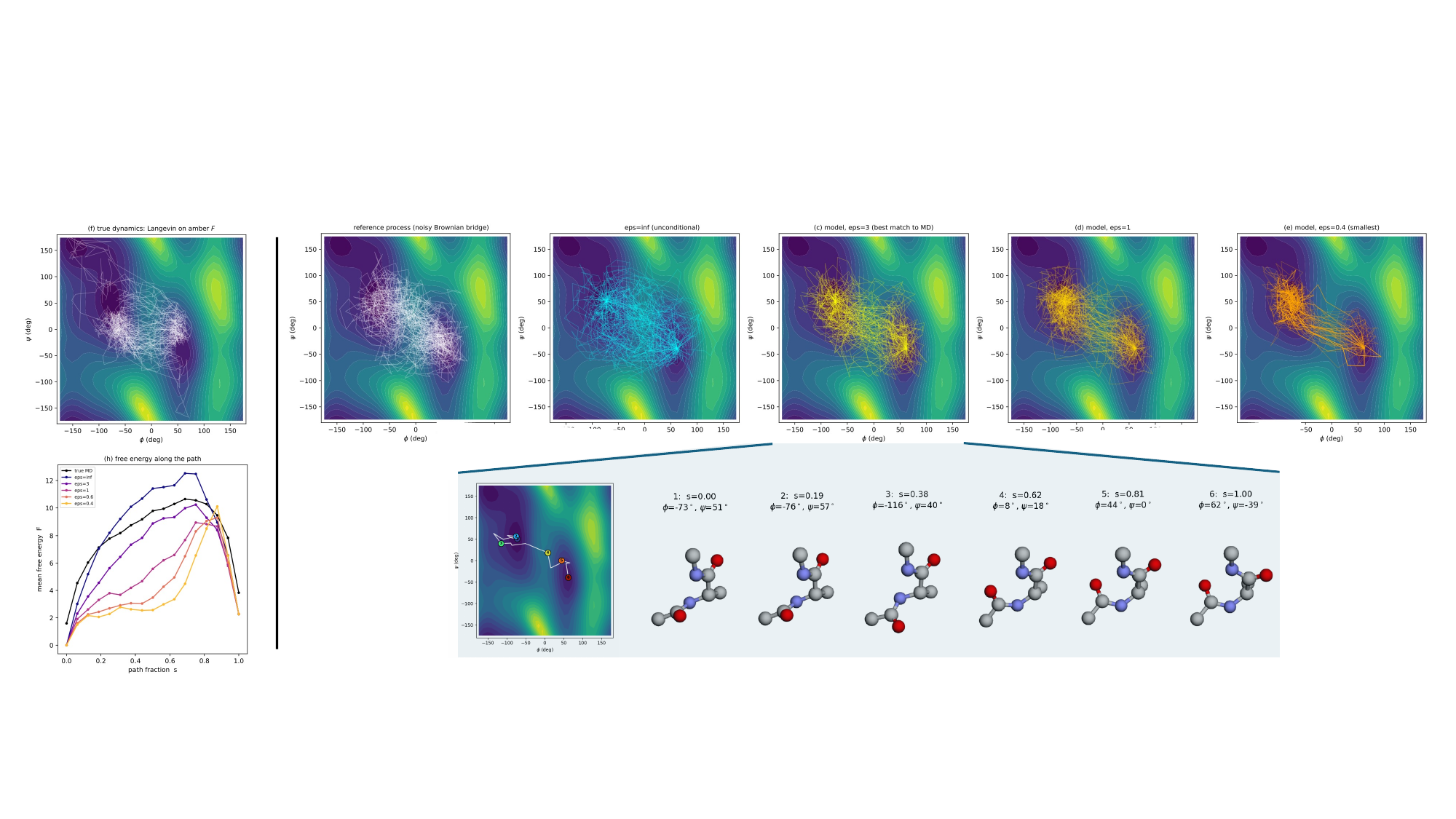}
    \caption{Transition Path Sampling for the Alanine Dipeptide molecule. We depict transition dynamics for various value of the temperature parameter. For small $\epsilon$ the model reduces to the optimal path, minimizing the transition mean free-energy.}
    \label{fig:md}
\end{figure}

Finally, we conclude with an example of Transition Path Sampling (TPS) in Molecular Dynamics (MD), consisting
in sampling MD trajectories with restricted initial and target states \citep{dellago1998transition, jing2024generative, xie2026enhanced}. 
A common approach for tackling such problem is known as Bias Potential Enhanced Sampling (BPES), where the stochastic dynamics are augmented with a bias potential such that the corresponding dynamics coincides with samples from the true transition path distribution \citep{laio2002escaping}. \citet{holdijk2023stochastic} show that the BPES problem 
is indeed a SB problem, and \citet{kappen2016adaptive} derive a solution from the point of view of stochastic optimal control, given by
\begin{align}
\pi^\ast \propto \pi(\bx_{0:T}) e^{-C(\bx_{0:T})}~,
\end{align}
that is, the optimal transition path distribution is as a reweighing of any distribution between the initial and target states by an exponential cost. Our formalism adapts naturally to this setup. We consider a joint distribution over the whole trajectory $p(\bx_{0:T})$, with the unconditional model trained on a reference process (Brownian motion in our case). Thus, the scope of the unconditional model is to learn the correct  marginal distributions of the initial and target states. Then we consider an exponential tilt defined by a cost $C(\bx_{1:T-1}) = \frac{1}{T-1}\sum_{k=1}^{T-1} F(\bx_{k})$, which corresponds to the mean free-energy potential along the path. 
We apply this formalism to the Alanine Dipeptide (AD) molecule. We restrict the states to be descripted by the two dihedral angles $\phi$ and $\psi$. Figure \ref{fig:md} shows example of trajectories for various temperature values. When $\eps$ is large enough the model produces trajectories analogous to the reference process, while when the temperature decreases we obtain more optimal trajectories, which resemble closely the simulated MD ones. For $\eps=3$, which we found to be the best match to the MD dynamics, we depict an instance of a trajectory with the corresponding conformation evolution.  

\section{Outlook}

In this work, we exposed a connection between exponentially-tilted diffusion models and entropic optimal transport. Specifically, we showed that training a standard diffusion model on a joint distribution naturally solves a data-regularized EOT problem.
This result brings valuable insights both theoretically and practically.

From a theoretical viewpoint, our result is a step toward more general hybrid aligned Schrödinger Bridges systems, where there is an interplay between a cost function and
the prior given by data distribution. 
Furthermore, more on the speculative side, this is a further indication that these generative and optimal transport problems are indeed all related. Perhaps it is not unfeasible to postulate that there exists a more general formulation where these emerge as special cases. 

From a practical standpoint, our framework shows that one can solve various optimal transport and Schrödinger Bridge problems simply by training a single diffusion model. This completely avoids the expensive iterative training routines (such as IPFP) typically required by Schrödinger Bridges \citep{ruschendorf1995convergence, ireland1968contingency, essid2019traversing, shi2023diffusion}. At inference time, practitioners can easily adjust both the cost function and a temperature parameter to balance the transport cost against the data prior for their specific task. Furthermore, because the model is trained on the full joint distribution, there is no need to fix source and target variables beforehand; one can immediately sample transport plans between any chosen partition of the variables at test time, even when the input and output dimensions do not match ($\dim X \neq \dim Y$).
As demonstrated in our experiments, learning the joint distribution, instead of a targeted map between the spaces, enables a fully generative treatment of any classifier or regressor included in the data space. This approach naturally yields uncertainty estimates and measures of prediction quality \cite{talloen2007ni, bertolini2023explaining}. Moreover, access to multiple complimentary data modalities improves interpretability, as some are inherently more interpretable than others \cite{bertolini2024enhancing}.

For future work, it would be interesting to extend our duality to diffusion dynamics on manifolds and Lie groups \citep{de2022riemannian, huang2022riemannian, zhu2024trivialized, bertolini2025diffusion}. 
Another promising avenue is exploring what happens when the cost function is learned as a policy within reinforcement learning frameworks \citep{nachum2020reinforcement}, which could reveal the exact optimal transport problem being solved under policy optimization.


\bibliography{references}
\bibliographystyle{iclr2025_conference}

\appendix

\section{Experimental details}

\subsection{Tox21 Bridge: Experimental Details}
\label{app:tox21_details}

\paragraph{Task Formulation and Dataset.}
We utilize the Tox21 benchmark partitioned into two activity classes: $2{,}872$ toxic (active) and $4{,}959$ non-toxic (inactive) molecules. We consider a molecule toxic if it is active in any of the endpoints in the dataset. The reference joint distribution is modeled over the concatenated state vector $\bu = [\bx, \by] \in \mathbb{R}^{1024}$, where $\bx \in \mathbb{R}^{512}$ and $\by \in \mathbb{R}^{512}$ denote toxic and non-toxic representations, respectively.

We apply a single deterministic 80/20 train/test split per class: the training set is used to fit the joint diffusion models and the scoring oracle. Source parent molecules are drawn strictly from the held-out test split of the source class. No evaluated test molecule is accessible during training.

\paragraph{Network Architecture.}
The score backbone is implemented as a MLP network, with three fully-connected layers of width $512$ with SiLU non-linearities. Timestep conditioning is injected via a $64$-dimensional sinusoidal embedding passed through a two-layer MLP with SiLU activations. The architecture has a task-specific two-layer MLP ($512 \to 512 \to 1024$, SiLU) predicting clean continuous representations $\hat{\mathbf{x}}_0$ prediction head.
We follow a Variance-Preserving (VP) SDE in data prediction parameterization, using a cosine noise scheduler with $T = 500$ steps. 
Optimization is performed with Adam ($\text{lr} = 10^{-4}$, weight decay $10^{-4}$, batch size $256$) over a fixed number of $80$ epochs.

\paragraph{Bridge Sampling via Diffusion Posterior Sampling.}
Conditional bridging is executed at inference via Diffusion Posterior Sampling (DPS). Beginning from standard Gaussian noise $[\mathbf{x}_T ,\by_T] \sim \mathcal{N}(\mathbf{0}, \mathbf{I})$, each reverse step computes Tweedie's clean estimates $(\hat{\mathbf{x}}_0, \hat{\by}_0)$ and injects two likelihood score gradients adaptively scaled by $\zeta / \|\mathbf{r}\|_2$:
\begin{itemize}
    \item \textbf{Anchor Guidance:} Treats the fixed source parent as a hard measurement on the conditioned channel of $\hat{\mathbf{x}}_0$, using strength $\zeta_{\text{anchor}} = 2.0$ to pin the parent trajectory.
    \item \textbf{Cost Guidance:} Implements the energy tilt $\exp(-\|\bx - \by\|_2^2 / \epsilon)$ by gradient descent on the squared-Euclidean CDDD distance between generated and conditioned channels with scaling $\zeta_{\text{cost}} = 1/\epsilon$.
\end{itemize}

\subsection{QM9}

The experiments use the QM9 dataset with hydrogens removed. These are added with the RDKit package to the generated molecules. The model is configured for joint learning of molecular coordinates, atom types, bond types, and continuous molecular properties within a single diffusion framework, with $T=500$ diffusion timesteps. It combines two continuous Gaussian Ornstein–
Uhlenbeck processes (one for 3D coordinates and one for properties, both trained with an MSE loss under the $x_0$-prediction formulation), with two discrete multinomial diffusion interpolants for atom and bond types \citep{austin2023structureddenoisingdiffusionmodels}. For the continuous processes we chose a cosine scheduler for the coordinate kernel and an adaptive scheduler with parameter $\nu=4.0$ for the properties kernel. 
For the discrete processes we chose both adative schedulers with parameters $\nu=2.5$. As a prior distribution we chose an uniform distribution over the atom type classes and a degenerate distribution collapsing to the ``no-bond'' class for the bond types classes. 
The model is a variant of an equivariant EQGAT GNN \citep{le2022equivariant, le2023navigating} with an additional head for the property predictions.

\subsection{Alanine dipeptide: experimental details}
\label{app:tps-alanine-details}

\paragraph{Task.} The system is vacuum alanine dipeptide (Ac-Ala-NMe) with the amber99sb-ildn
force field \citep{holdijk2023stochastic}, the canonical PIPS transition-path-sampling
benchmark. Each configuration is reduced to its two backbone dihedrals $(\phi,\psi)$; the two
metastable states are the amber minima $\mathrm{C7eq}$ ($\phi<0$) and $\mathrm{C7ax}$
($\phi>0$). The task is to  learn a distribution over whole $\mathrm{C7eq}\!\to\!\mathrm{C7ax}$
transition paths $\bu=((\phi_0,\psi_0),\dots,(\phi_L,\psi_L))$ with $L=16$ (so $L{+}1=17$
frames), and generate mean free-energy minimized endpoint-pinned transition paths between the two minima.

\paragraph{Data.} Three physical ingredients are computed once and cached.
\emph{(i) Effective potential.} The amber \emph{adiabatic} energy surface $F(\phi,\psi)$ is
built on a $32\times32$ grid: at each grid cell the two dihedrals are held by stiff harmonic
torsion restraints (force constant $3000\,\mathrm{kJ\,mol^{-1}}$) while every other degree of
freedom is energy-minimized; the recorded amber potential is
converted to $F=E/k_BT_{300}$ and shifted so $\min F=0$. On this surface $\mathrm{C7ax}$ lies
$\approx2.3\,k_BT$ above $\mathrm{C7eq}$ and the $\phi\!=\!0$ barrier is $\approx15\,k_BT$.
\emph{(ii) Endpoint clouds;} the marginals of the basin $R,P$ are harvested by short \emph{unbiased}
Langevin MD ($300\,\mathrm K$, friction $2\,\mathrm{ps^{-1}}$, $1\,\mathrm{fs}$ timestep,
$500$-step equilibration, then $1500$ frames each on a stride of $4$) launched from the
minimized structures $\mathrm{C7eq}$ / $\mathrm{C7ax}$; frames that leak beyond the radius of the basin $40^\circ$ 
are removed. This is real local dynamics, sampling only the easy in-basin equilibrium.
\emph{(iii) Reference path ensemble.} 
Each reference path is built as a Brownian bridge between the two
metastable states. We draw endpoints $a_0\sim\hat\mu_{\mathrm{C7eq}}$ and
$a_L\sim\hat\mu_{\mathrm{C7ax}}$, and take the shortest
torus arc $\Delta=\mathrm{wrap}(a_L-a_0)$, where $\mathrm{wrap}(\cdot)$ maps an
angle to $(-\pi,\pi]$. On the grid $s_k=k/L$, $k=0,\dots,L$, the path is a
straight interpolation plus a pinned Gaussian bridge,
\begin{equation}
  a_k=\mathrm{wrap}\!\big(\,a_0+s_k\,\Delta+\sigma_{\mathrm{bb}}\,B_k\,\big),
  \qquad
  B_k=W_k-s_k\,W_L,
\end{equation}
with $W_k=\sum_{j\le k}\xi_j$ a random walk ($\xi_j\sim\mathcal N(0,\tfrac1L I_2)$,
$W_0=0$) and $\sigma_{\mathrm{bb}}=1.5$ rad. The subtraction $s_k W_L$ pins the
bridge, $B_0=B_L=0$, so the endpoints are kept exactly. Each angle is finally
embedded on the circle,
$u_k=(\cos\phi_k,\sin\phi_k,\cos\psi_k,\sin\psi_k)$, giving
$u=(u_0,\dots,u_L)\in\mathbb R^{4(L+1)}$; the score model is trained on these
embeddings and angles are read back by $\phi=\operatorname{atan2}$.

\paragraph{Network parametrisation.} A single diffusion model is trained over the flattened
embedded paths. The denoiser is a residual MLP ($\varepsilon$-prediction; hidden width $512$,
depth $5$, SiLU) with a standard DDPM variance-preserving schedule of $T=200$ timesteps; inputs
are standardized (per-coordinate mean/std) before training. The model is unconditional over the
whole path, no cost, temperature, or transition information is built in.

\paragraph{Training.} Adam at learning rate $5\times10^{-4}$, batch size $256$, gradient-norm
clipping at $1.0$, for $8000$ steps, minimizing the usual $\lVert\varepsilon_\theta-\varepsilon\rVert^2$
denoising loss.

\paragraph{Trajectory generation.} The running cost is
$C(\bu)=\tfrac1{L-1}\sum_{k=1}^{L-1}F(\phi_k,\psi_k)$ (mean interior free energy; endpoints
excluded). The sampling is realized by exact importance
reweighting \citep{noe2019boltzmann}: unconditional model paths are systematically resampled under
$w\propto e^{-C/\eps}$ ($\eps=\infty$ leaves the reference ensemble unchanged), spanning
$\eps\in\{\infty,3,1,0.6,0.4\}$. The endpoint-conditioned reactive bridge is obtained by
inpainting: the four embedded coordinates of the first and last frame are pinned to the target
$\mathrm{C7eq}$/$\mathrm{C7ax}$ values by RePaint replacement at every reverse step while the
interior is sampled under the score (and optionally reweighted by $C$). 
The physical reference the path model is meant to approximate is the true
reduced-coordinate process, obtained by running overdamped Langevin dynamics directly on the
amber free-energy surface $F(\phi,\psi)$.

\end{document}